\documentclass[conference]{IEEEtran}
\usepackage{times}

\usepackage[numbers]{natbib}
\usepackage{multicol}
\usepackage[bookmarks=true]{hyperref}

\usepackage{graphicx}
\usepackage{amsmath,amssymb}
\usepackage{booktabs}

\makeatletter

\long\def\@makecaption#1#2{%
  \ifx\@captype\@IEEEtablestring%
    \setbox\@tempboxa\hbox{\normalfont\footnotesize {#1.}\nobreakspace\nobreakspace #2}%
    \ifdim \wd\@tempboxa >\hsize%
      \setbox\@tempboxa\hbox{\normalfont\footnotesize {#1.}\nobreakspace\nobreakspace}%
      \parbox[t]{\hsize}{\normalfont\footnotesize\noindent\unhbox\@tempboxa#2}%
    \else%
      \hbox to\hsize{\normalfont\footnotesize\box\@tempboxa\hfil}%
    \fi%
    \par\vskip 5pt%
  \else%
    \@IEEEfigurecaptionsepspace%
    \setbox\@tempboxa\hbox{\normalfont\footnotesize {#1.}\nobreakspace\nobreakspace #2}%
    \ifdim \wd\@tempboxa >\hsize%
      \setbox\@tempboxa\hbox{\normalfont\footnotesize {#1.}\nobreakspace\nobreakspace}%
      \parbox[t]{\hsize}{\normalfont\footnotesize\noindent\unhbox\@tempboxa#2}%
    \else%
      \ifCLASSOPTIONconference \hbox to\hsize{\normalfont\footnotesize\hfil\box\@tempboxa\hfil}%
      \else \hbox to\hsize{\normalfont\footnotesize\box\@tempboxa\hfil}%
      \fi%
    \fi%
  \fi}
\makeatother

\begin{document}

\title{Diagnosing and Characterizing Actuator Latency and Estimation Mismatch in Low-Cost Servo-Actuated Quadruped Locomotion}


\author{
Chaitanya Parate$^{1}$, Akash Kumar$^{2}$, and Jagadeesh Kadiyam$^{3}$\\[5pt]
\small $^{1}$Department of Computer Engineering and Technology, Dr. Vishwanath Karad MIT World Peace University, Pune, Maharashtra, India\\[3pt]
\small $^{2}$Centre for AI and Robotics, Indian Institute of Technology Mandi, Himachal Pradesh, India\\[3pt]
\small $^{3}$Department of Ocean Engineering and Naval Architecture, Indian Institute of Technology Kharagpur, West Bengal, India
}

\maketitle

\begin{abstract}
Moving a simulation-trained quadruped policy onto a low-cost robot exposes timing and estimation mismatches all along the command-to-foot chain. On the Hiwonder ROSpug, an STM32 co-processor serves only one servo read per request (about 20~ms each, 240~ms for 12 joints), so our 20~Hz (50~ms) controller has to walk open-loop on a software observer. Swapping the nominal 40~ms first-order filter for an unshifted second-order observer halves benchtop prediction error, yet 36 runway trials ($N=4$ seeds) show no statistically detectable gain. We audit the full pipeline to find out why. Direct SDK step tests ($N=480$) reveal an interval-censored pre-motion wait of about 46~ms inside the STM32-to-servo path. At matched voltage, standing load leaves initial timing unchanged ($p=0.892$) but slows the completed 50\% rise by 27.7~ms ($p=0.015$, excluding 9 stalled lifts). Re-scoring 40~Hz bench traces at the instant the policy actually observes the joints, 50~ms after the previous command, exposes a phase-alignment trap: a second-order filter fitted to immediate polls (+14~ms) double-counts the 50~ms tick and trails the nominal filter when unloaded on three of four calves, while under load both sit within 0.02$^\circ$--0.42$^\circ$ of each other, far inside the 3$^\circ$ to 5$^\circ$ linkage play. At 20~Hz, second-order poles on the fast calves are also poorly identifiable because motor lag settles within one zero-order-hold tick; polling at about 40~Hz within each step resolves them. Runway audits further show 84\%--86\% rear-clamp pinning and wide between-seed variance. A counterbalanced ABBA follow-up with widened rear bounds, a corrected back-right curve, post-clamp observer input and rotated IMU axes still finds no detectable observer advantage ($p=0.44$--$0.92$) and reveals degraded attitude under untrimmed swing.
\end{abstract}

\IEEEpeerreviewmaketitle

\section{Introduction}

Picture a quadruped policy learning to walk in a fast physics simulator. Whenever the policy asks a joint to bend, the simulated joint responds almost at once. On a real low-cost robot dog, the same command first has to pass through neural inference on the onboard computer, serial wiring, a microcontroller co-processor, servo firmware and a metal pushrod linkage. When the hardware reacts more slowly than the simulator assumed, the policy acts on stale expectations and the robot stumbles, a classic driver of the \emph{sim-to-real} gap in legged locomotion \cite{tan2018sim,hwangbo2019learning,kumar2021rma,bouteiller2021random}.

Why not simply read each servo's internal potentiometer at every step? On our Hiwonder ROSpug, the hardware gets in the way. The onboard Jetson Nano cannot communicate directly with the 12 leg servos; every command and sensor request passes through a helper STM32 microcontroller over \texttt{/dev/rrc} using a custom serial protocol. Unlike boards with a group bulk-read command, this interface responds to only one joint at a time. Even with direct SDK calls that bypass ROS, a single read blocks for about 20~ms, so polling all 12 servos takes about 240~ms, almost five ticks of our 20-Hz walking loop ($\Delta t=50$~ms). Turning on live readback during walking dropped the loop to about 4~Hz, caused packet loss, and caused IMU and gyroscope crosstalk. The policy therefore operates in an open-loop manner and relies on a software observer: a lightweight filter on the Jetson that predicts each joint's angle and velocity from recent commands alone.

This constraint produced an apparent paradox. On the bench, replacing a naive 40-ms first-order filter with an unshifted second-order observer cut angle-prediction error by more than half, yet 36 runway walks across four trained seeds showed no significant improvement. Prior low-cost quadruped studies have demonstrated delay-aware policies \cite{weddington2026cost}, but they rarely test falsifiable predictions across the entire command-to-foot chain. In this work, we formulate and test three falsifiable hypotheses:

\begin{itemize}
    \item \textbf{H1 (Timing and load):} Bypassing ROS and 20-Hz logger pairing will still leave a $>15$-ms per-joint read block and a non-zero pre-motion wait inside the STM32-to-servo path, and standing body weight at matched voltage will lengthen step rise time and periodic lag.
    \item \textbf{H2 (Identifiability and phase):} Under 20-Hz zero-order-hold (ZOH) excitation, second-order poles will be poorly identifiable whenever $\tau_\mathrm{shift}<50$~ms, and an observer calibrated to immediate bench polls (+14~ms) will lose its advantage at the deployment start-of-tick phase (+50~ms), leaving sub-degree filter differences below the 3$^\circ$--5$^\circ$ linkage play.
    \item \textbf{H3 (Runway):} Switching from the nominal first-order to the calibrated second-order observer will give no statistically detectable gain in attitude or heading drift at $N=4$ seeds, under either the legacy clamps or widened rear bounds with post-clamp observer input.
\end{itemize}

We examine the pipeline at three levels, one per hypothesis:

\begin{enumerate}
    \item \textbf{Actuator timing and load (H1).} Direct SDK tests place the 20-ms read delay inside the STM32-to-servo path, with interval-censored first register motion near 46~ms. At matched voltage, load does not shift initial timing ($p=0.892$, 95\% CI $[-9.9,+8.6]$~ms) but slows the completed 50\% rise by 27.7~ms ($p=0.015$, excluding 9 stalled lifts) and adds a descriptive 36.8~ms of 40-Hz lag.
    \item \textbf{ZOH identifiability and deployment phase (H2).} A 50-ms shift captures over half of the bench gain, and $\tau_\mathrm{shift}<50$~ms limits second-order identifiability at 20~Hz (resolved with about 40-Hz intra-step reads). In the true deployment phase (+50~ms), the nominal 40-ms filter outperforms the unshifted second-order filter when unloaded on three of the four calves---front-left (FL), front-right (FR), and back-left (BL)---and trails only on the slower back-right (BR) unit, because the bench fit double-counts the control tick.
    \item \textbf{Deployment bottlenecks and ABBA follow-up (H3).} Auditing the 36 walks shows 84\%--86\% rear-calf clamp pinning. A counterbalanced ABBA comparison (8 walks, $N=4$ seeds) that widens the rear bounds, fixes the back-right calibration curve and feeds post-clamp angles to the observer more than doubles the reconstructed rear excursion, yet still yields no detectable observer gain ($p=0.44$--$0.92$) and degrades attitude under untrimmed swing.
\end{enumerate}

The rest of this article will cover the following: Section~II reviews related work, Section~III describes the platform and experiments, Section~IV reports the results in hypothesis order, Section~V discusses the mechanistic findings and limitations, and Section~VI concludes.

\section{Related Work}

\textbf{Handling actuator delays in sim-to-real:} Simulators usually apply joint torques instantly. For torque-controlled quadrupeds, prior work models the actuators, often with neural ``actuator networks'' learned from logs \cite{tan2018sim,hwangbo2019learning,rudin2022learning}, or randomizes delays alongside joint-state histories \cite{kumar2021rma,bouteiller2021random,lee2020learning}. These methods target high-end CAN-bus direct-drive robots with fast encoders. Low-cost serial hobby servos bring different problems: bus queueing, dead time before motion, and linkage play.

\textbf{Rhythmic CPG priors:} Policies Modulating Trajectory Generators (PMTG) and CPG-RL let a learned policy modulate a smooth oscillator baseline instead of generating joint targets from scratch \cite{iscen2018pmtg,bellegarda2022cpgrl}, and recent work has brought CPG priors to budget quadrupeds \cite{wu2026unified}. We use the same structure so that the robot keeps walking reliably and falls do not mask the timing effects we want to measure.

\textbf{Where prior low-cost studies stop:} \citet{weddington2026cost} measured actuator transport lag above 50~ms on cost-constrained quadrupeds, including Mini Pupper~2, and paired a forward delay model with a time-aware network that learns a CPG on its own. Classical legged state estimators, meanwhile, assume timely encoders \cite{bloesch2013state,hartley2020contact}. Still missing is an end-to-end hardware diagnosis that separates logger poll timing from the deployment observation phase, checks ZOH identifiability at 20~Hz, and traces how clamps and linkage play affect observer transfer.

\section{Approach and Experimental Setup}

\subsection{Hardware Platform and the Firmware Feedback Lock}

Our testbed is the Hiwonder ROSpug, a low-cost 12-DoF quadruped powered by an 11.1-V 3S LiPo battery and HTS-30HS serial bus servos (115{,}200~baud; 10.47~rad/s no-load speed and 2.94~N$\cdot$m stall torque at 12~V\footnote{Hiwonder HTS-30HS serial bus servo datasheet: \url{https://www.hiwonder.com/products/hts-30hs}.}). The Jetson Nano never connects directly to the servo bus; every command and sensor request goes through an STM32 microcontroller over \texttt{/dev/rrc} at 500{,}000~baud. Hiwonder's standalone servo board supports group bulk reads, but the ROSpug's STM32 firmware allows only one joint at a time, behind a shared lock and a 100-ms waiting queue.

That single detail breaks live joint feedback. To determine whether the roughly 20-ms read delay was due to ROS or the STM32, we bypassed ROS using direct Python SDK calls (Step 0, $N=8{,}439$ reads). One servo poll still blocked for $20.00\pm0.95$~ms ($p_{95}=22.31$~ms), matching the 20.10~ms mean ROS round trip ($N=300$). A full 12-joint read therefore takes about 240~ms (241~ms over ROS), nearly five 50-ms ticks. Polling anyway dropped the 20-Hz loop to about 4~Hz, froze half the channels between sweeps, triggered serial timeouts and IMU gyroscope noise spikes, and refreshed round-robin joints only about every 0.6~s. The Jetson ONNX policy ($\Delta t=50$~ms) must therefore run in an open-loop manner on a software observer.

\subsection{Signals Along the Command-to-Foot Chain}

Five quantities describe one knee joint as shown in Table~\ref{tab:signals}. $u(t)$: the PWM command sent by the computer; $\tilde{q}(t)$: the observer's open-loop estimate; $\hat{q}(t)$: the servo's internal potentiometer register angle, readable only on the bench; $q(t)$: the true angle of the lower calf link beyond the four-bar pushrod, measured only statically; and $\dot{q}(t)$: the true velocity, never measured directly. Keeping these apart matters throughout: the computer acts on $\tilde{q}$, calibration checks $\hat{q}$, and the ground feels $q$.

\begin{table}[htbp]
    \centering
    \caption{Signals, sources and available measurements along the command-to-motion path.}
    \label{tab:signals}
    {\footnotesize
    \setlength{\tabcolsep}{3pt}
    \begin{tabular}{llll}
        \toprule
        Signal & Meaning & Source & Available \\
        \midrule
        $u(t)$ & PWM command & Recorded & Yes \\
        $\tilde{q}(t)$ & Estimate from command history & Computed & Yes \\
        $\hat{q}(t)$ & Servo register angle (not output link) & Recorded & Yes \\
        $q(t)$ & True output-link angle (four-bar) & Bench, static & Static only \\
        $\dot{q}(t)$ & True joint velocity & Not measured & No \\
        \bottomrule
    \end{tabular}}
\end{table}

\subsection{Locomotion Controller, Pushrod Calibration, and Clamps}

With the signals defined, we turn to the controller. A built-in 12-oscillator Hopf central pattern generator (CPG) \cite{ijspeert2008cpg} sets a rhythmic trot baseline (1.25-s stride, 60\% stance), which a 16-action PPO policy \cite{schulman2017ppo} modulates within the PMTG/CPG-RL framework \cite{iscen2018pmtg,bellegarda2022cpgrl}; the policy was trained in Isaac Lab \cite{mittal2023orbit} at 20~Hz ($\Delta t=50$~ms). At the start of tick $k$, the 60-dimensional observation reads its joint-state slice obs[12:36] from observer state $\tilde{q}[k-1]$, which was updated at the end of tick $k-1$ from command $u[k-1]$; it is thus an estimate for 50~ms after $u[k-1]$ was sent. Velocity is $\dot{\tilde{q}}[k-1]=(\tilde{q}[k-1]-\tilde{q}[k-2])/\Delta t$. Proportional roll compensation ($K_\mathrm{roll}=0.35$) counters lateral roll, and extra command smoothing is off.

Mapping knee angle to PWM is non-linear because each calf servo sits in the thigh and drives the lower calf through a four-bar linkage. We stepped each leg up and back down through 7--8~PWM positions (Test 13), measured the knee angle with a digital angle gauge (about 1$^\circ$ precision), and fitted a cubic per leg (Table~\ref{tab:cubic}). At the same PWM, up and down strokes differed by 3$^\circ$--5$^\circ$ (4$^\circ$ over two sweeps on FL; single-pass 3$^\circ$ FR, 4$^\circ$ BL, 5$^\circ$ BR), pointing to play and friction in the pushrod pins. A separate check over 11 upward angles per leg with a manual protractor (1$^\circ$ markings) gave a 0.666$^\circ$ mean fit error, smaller than one tick mark.

One detail which matters later is that, in the original 36 walking trials, safety clamps held each rear knee to a narrow 35-PWM window ([470, 505] BR; [495, 530] BL), against a 165-PWM front window ([340, 505] FR; [495, 660] FL). In the follow-up ablation, we widened the rear bounds to [345, 536] (BR) and [464, 620] (BL) and fed post-clamp angles into the observer.

\begin{table}[htbp]
    \centering
    \caption{Per-leg four-bar calf cubics $c_3x^3+c_2x^2+c_1x+c_0$ (angles in degrees, $p$ in PWM). Forward curves $q(p)$ match Fig.~\ref{fig:audit}; inverse curves $p(q)$ map desired angles to PWM.}
    \label{tab:cubic}
    {\scriptsize
    \setlength{\tabcolsep}{3pt}
    \begin{tabular}{llrrrr}
        \toprule
        Leg & Map & $c_3$ & $c_2$ & $c_1$ & $c_0$ \\
        \midrule
        FL & $q(p)$ & 7.368486e-7 & -1.127833e-3 & 3.029763e-1 & 118.9957 \\
        FR & $q(p)$ & -5.544683e-7 & 9.050995e-4 & -2.057977e-1 & 26.5838 \\
        BR & $q(p)$ & -1.111111e-7 & 7.857143e-6 & 3.415552e-1 & -76.8758 \\
        BL & $q(p)$ & -2.402947e-6 & 3.438906e-3 & -1.882959e0 & 464.5145 \\
        \midrule
        FL & $p(q)$ & -1.692589e-4 & 3.957528e-2 & -6.740575e0 & 874.9579 \\
        FR & $p(q)$ & 1.072350e-4 & -3.004986e-2 & 6.277253e0 & 133.0520 \\
        BR & $p(q)$ & 6.473938e-5 & -6.973053e-3 & 3.584871e0 & 217.3452 \\
        BL & $p(q)$ & 4.259231e-4 & -1.121981e-1 & 5.751157e0 & 549.7928 \\
        \bottomrule
    \end{tabular}}
\end{table}

\subsection{Software Observers Compared}

Each observer is a small filter that predicts the servo angle $\tilde{q}(t)$ from past commands. A \emph{first-order} observer catches up along an exponential set by a single lag constant $\tau$:
\begin{equation}
H_1(s)=\frac{1}{\tau s+1}.
\label{eq:first}
\end{equation}

A \emph{50-ms command delay} feeds the observer last tick's command $u[k-1]$ instead of $u[k]$ to mimic dead time or polling lag. We compare seven variants (Table~\ref{tab:mae}): Nominal ($\tau=40$~ms, unshifted); Delayed nominal ($\tau=40$~ms, 50-ms shift); Tuned first-order ($\tau$ fitted, unshifted); Delayed tuned first-order ($\tau$ fitted, 50-ms shift); Per-calf second-order (Model~C, unshifted); and Delayed second-order (Model~D, shifted), which add a natural frequency $\omega_n$ and damping ratio $\zeta$:
\begin{equation}
    G(s)=\frac{\omega_n^2}{s^2+2\zeta\omega_n s+\omega_n^2}.
    \label{eq:second}
\end{equation}

The seventh, the Shared observer, is an \emph{unshifted} second-order filter with the Model~C structure ($\omega_n=22.492$~rad/s, $\zeta=0.889$, low-frequency group delay $2\zeta/\omega_n\approx79$~ms), frozen from an initial front-left fit and reused on all legs. With no explicit shift, bilinear (Tustin) discretization of $G(s)$ at 20~Hz gives the deployed recurrence directly, and it is used identically in training and on hardware:
\begin{equation}
    \begin{aligned}
        \tilde{q}[k]&=b_0u[k]+b_1u[k-1]+b_2u[k-2]\\
        &\quad-a_1\tilde{q}[k-1]-a_2\tilde{q}[k-2],
    \end{aligned}
\label{eq:tustin}
\end{equation}
where $b_0=b_2=0.1365233$, $b_1=0.2730467$, $a_1=-0.5905296$ and $a_2=0.1366229$ ($H(1)=1.0$). We score every filter by register-angle mean absolute error (MAE) over six calibration and five held-out profiles per calf.

\subsection{How We Tested Each Piece of the Pipeline}

\begin{figure*}[htbp]
    \centering
    \includegraphics[width=\textwidth]{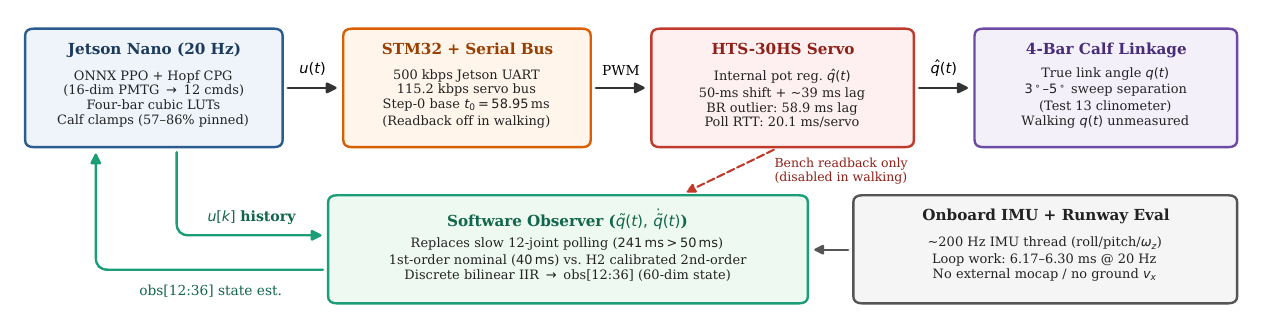}
    \caption{Overview of the ROSpug actuation and estimation path. Because single-servo STM32 polling takes 20.1~ms per joint (about 241~ms for 12 servos), walking policies rely on an open-loop, command-driven observer ($\tilde{q}(t)$, $\dot{\tilde{q}}(t)$) feeding obs[12:36], while downstream safety clamps and 3$^\circ$--5$^\circ$ four-bar branch separation sit between the commanded PWM and the true output-link motion $q(t)$.}
\label{fig:overview}
\end{figure*}

Figure~\ref{fig:overview} maps the setup. Four experiments move from the actuator outward to the walking robot and then back into simulation.

\textbf{1) Direct step tests and standing sweeps (Step 0; H1):} To separate ROS and 20-Hz logger pairing from the combined host-SDK, STM32, servo-bus and potentiometer path (whose sub-stages would need a logic analyzer or optical encoder to split), we sent small steps ($\pm21$~PWM, $D\in\{10,25,50,100\}$~ms, 5 repeats per direction on all 12 servos, 480 trials) through the Python SDK and polled each register about every 20~ms (first poll at 9.6~ms). Discrete polls catch only the first changed sample, so the true onset is interval-censored between the last unchanged and the first changed poll; we also interpolate the halfway rise time $t_{50\%}$. Separately, we analyze a 7{,}200-step standing dataset that swept each joint for 20~s (chirps, steps, noise, zero hold) with unexcited joints unpowered; read contention against a 30-Hz loop gave bimodal step intervals (mean 33.5~ms, max 61.7~ms) at sagged voltage (10.4--10.9~V), analyzed by 1-ms cross-correlation.

\textbf{2) Benchtop and matched-voltage load tracking (H1, H2):} Each calf ran 11 unloaded profiles at 20~Hz: eight sine waves (0.5--3.0~Hz), one walking replay and two steps (6 fit, 5 held out; steps excluded from lag checks). Each tick sent $u[k]$ and immediately read $\hat{q}[k]$, before the motion finished. To isolate poll phase, intra-step identifiability and load at matched voltage (12.0--12.3~V), we ran a paired unloaded (suspended) vs.\ standing suite on all four calves (40+40 Step 0 pulses at $D=50$~ms and 20+20 five-profile wave runs) with \emph{two} reads per tick (+14 and +34~ms, about 40~Hz effective) while the 11 supporting joints held position. Interpolating this stream lets us score observers both at the immediate poll (+14~ms) and at the deployment start-of-tick instant $t_k=t_{k-1}+50$~ms.

\textbf{3) Multi-seed runway trials and ABBA follow-up (H3):} Table~\ref{tab:arms} defines the walking conditions on a 5.0-m rubber runway (0.20~m/s forward command, readback off). Arm~1 pairs the nominal training delay with the nominal observer, Arm~3 a 50-ms training delay with the nominal observer, and Arm~4 a 50-ms training delay with the shared second-order observer; Arm~2 was omitted and Arm~5 ran only in simulation. We ran 4 seeds $\times$ 3 runs per arm (36 walks of 20~s; steady window $t\in[3,20]$~s, steps 61--400) in a fixed block order (Arm~1 $\to$ 3 $\to$ 4) with 60-s cooldowns (12.20 $\to$ 12.12~V).

The follow-up used 8 counterbalanced walks in two 4-run ABBA blocks ($A$ = Arm~3, $B$ = Arm~4; Block~1: Seed 42 $A\to B$, Seed 101 $B\to A$; Block~2: Seed 2026 $A\to B$, Seed 31415 $B\to A$; matched start near 12.1~V). Both arms shared the widened rear bounds, the BR curve, post-clamp observer input, ROS-aligned IMU axes rotated +90$^\circ$ CCW, updated stand neutrals and a 15-ms servo ramp with zeroed thigh trims. Because these changes hit both arms and the IMU frame rotated, the suite tests Arm~4 vs.\ Arm~3 under relaxed rear clamps; it neither isolates old vs.\ new clamps nor allows attitude comparison with the 36-trial set. Without motion capture, runway tests measure attitude stability, gyro-integrated heading drift and action smoothness rather than speed, distance, tracking error or cost of transport.

\textbf{4) Simulation convergence check (H3 control):} In Isaac Lab, the plant combined ActuatorNetMLP with a FIFO delay queue, and each arm's policy read obs[12:36] from its matched observer (Table~\ref{tab:arms}), driven by the un-delayed $u[k]$ as in \texttt{pug\_rl\_node.py} (Arms 1, 3, 4 and 5; 4 seeds; 3{,}000 iterations; 4{,}096 parallel environments).

\begin{table}[htbp]
    \centering
    \caption{Simulation and hardware conditions. The Isaac Lab plant uses \texttt{ActuatorNetMLP} plus a FIFO delay buffer; training and deployment both feed \texttt{obs[12:36]} from the listed observer.}
    \label{tab:arms}
    {\footnotesize
    \setlength{\tabcolsep}{3pt}
    \resizebox{\columnwidth}{!}{\begin{tabular}{lllll}
        \toprule
        Arm & Plant delay & Observer & Role & HW trials \\
        \midrule
        1 & $\mathcal{U}[16.5,40]$~ms & Nominal 1st ($\tau=40$~ms) & Baseline & 12 \\
        2 & $\mathcal{U}[16.5,40]$~ms & Shared 2nd & Omitted & -- \\
        3 & Fixed 50~ms & Nominal 1st ($\tau=40$~ms) & Delay control & 12 \\
        4 & Fixed 50~ms & Shared 2nd ($\omega_n=22.492$) & Treatment & 12 \\
        5 & $\mathcal{U}[20,80]$~ms & Nominal 1st ($\tau=40$~ms) & Broad (sim) & -- \\
    \bottomrule
    \end{tabular}}}
\end{table}

\section{Results}

\subsection{Step-Response Timing and Standing-Load Clues}

We begin by testing H1 directly, without the 20-Hz loop in the way: how long does a servo wait before moving? Across all 480 Step 0 tests, the time to reach the halfway point of a step ($t_{50\%}$) follows a straight line in the commanded duration $D$:
\begin{equation}
    t_{50\%}(D)=58.95\,\mathrm{ms}+0.350\,D,\qquad R^2=0.454.
    \label{eq:step}
\end{equation}

\begin{figure}[htbp]
    \centering
    \includegraphics[width=\columnwidth]{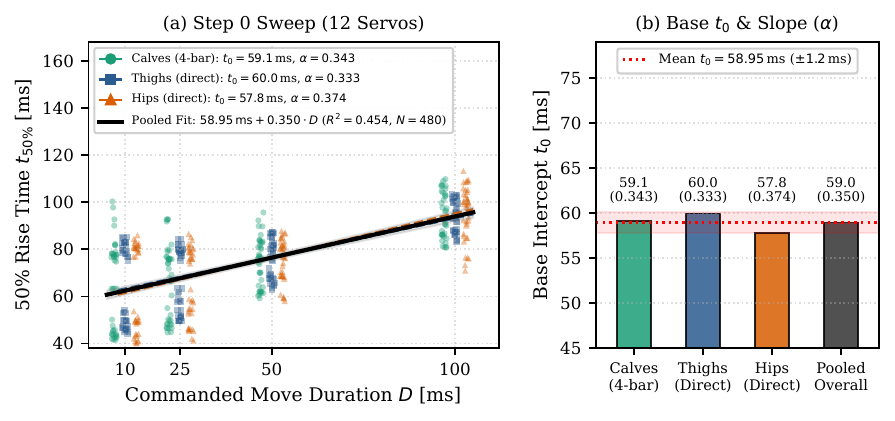}
    \caption{Whole-body Step 0 sweep ($N=480$). (a) 50\% rise time $t_{50\%}(D)=58.95+0.350D$ ($R^2=0.454$, 95\% CI). (b) Uniform base intercept $t_0$ across groups (59.10, 59.96, 57.78~ms; $\pm1.2$~ms).}
\label{fig:step0}
\end{figure}

All joint groups share nearly the same intercept (about 59~ms, within $\pm1.2$~ms; Fig.~\ref{fig:step0}), which points to a common path delay that does not depend on distal link mass. The modest trial-level $R^2$ reflects 20-ms poll quantization and unit spread ($R^2=0.529$ with per-servo intercepts; 0.988 across the four duration means of 64.3, 66.2, 75.4 and 94.6~ms). These timestamps cover the combined host-to-STM32-to-potentiometer path, not its sub-stages or output-link motion $q(t)$. At $D=50$~ms, the check at about 10~ms never shows motion; the first register change appears at $45.7\pm16.2$~ms (interval-censored), with $t_{50\%}=75.4\pm8.9$~ms.

Next, we isolate mechanical load. Under standing weight at sagged voltage (10.4--10.9~V, 7{,}200 steps), calf lag reaches 104--105~ms. To separate load from battery sag, we use the matched-voltage suite (12.0--12.3~V; Table~\ref{tab:followup}, Fig.~\ref{fig:stage2}b, 40 steps per condition). Initial register timing shows no detectable shift ($45.3\pm17.8$ vs.\ $44.7\pm23.3$~ms; $\Delta=-0.6$~ms, 95\% CI $[-9.9,+8.6]$~ms, Welch $p=0.892$). Under load, 9 of 40 steps stalled below 50\% stroke within the 350--370~ms window (33\%--46\% stroke, all while lifting the chassis: 4 FL, 4 BL, 1 FR). Excluding these right-censored stalls leaves a conservative +27.7~ms complete-case increase (95\% CI $[+5.8,+49.5]$~ms; 77.4 to 105.1~ms, $n=31$ vs.\ 40, Welch $p=0.015$; right-censored Mann--Whitney $p=0.013$), and 40-Hz periodic lag rises descriptively by $36.8\pm21.3$~ms over 16 paired runs (101.8 to 138.6~ms; +24.0 to +64.5~ms per calf, peaking at 173~ms on BR). In short, load does not delay the start of motion, but it does slow its completion.

\subsection{Bench-to-Deploy Phase Mismatch Explains the 54--83~ms Lag}

\begin{figure}[htbp]
    \centering
    \includegraphics[width=\columnwidth]{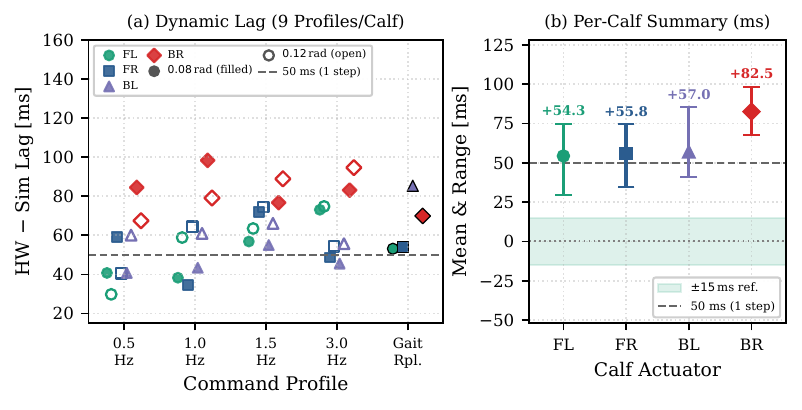}
    \caption{Cross-domain timing mismatch on nine dynamic profiles per calf (36 matched pairs). (a) Hardware-minus-simulation phase lag across sinusoids and gait replay. (b) Per-calf mean and range (shaded $\pm15$~ms band is a reference only; two step profiles excluded).}
\label{fig:lag}
\end{figure}

Next we compare the 20-Hz bench wave tests with Isaac Lab (Fig.~\ref{fig:lag}). The physical servos trail simulation by 54--83~ms (about 54--57~ms on FL, FR and BL; 83~ms on the slower BR), partly because each tick sent $u[k]$ and \emph{immediately} polled $\hat{q}[k]$ (+14~ms unloaded), inside the roughly 46-ms dead window. Moving the poll to +34~ms cuts the tick-indexed lag from 91.8 to 63.7~ms and FL unshifted MAE from 1.82$^\circ$ to 1.17$^\circ$.

\begin{figure}[htbp]
    \centering
    \includegraphics[width=\columnwidth]{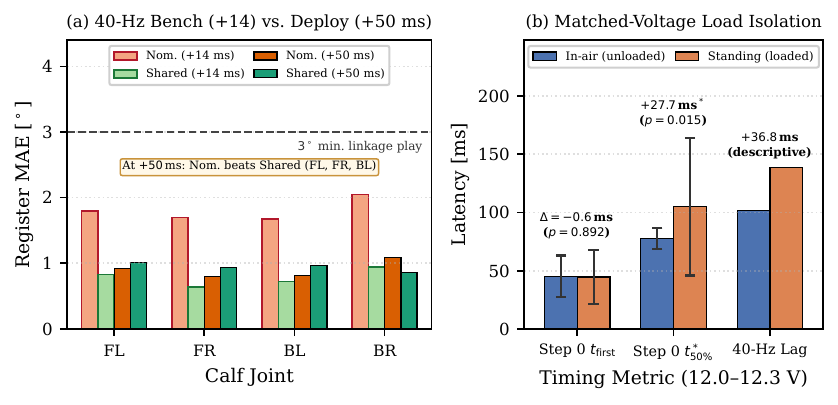}
    \caption{Stage-2 follow-up diagnostics. (a) Re-scoring 40-Hz waves at $+50$~ms flips the $+14$-ms win on FL, FR and BL, below $3^\circ$ linkage play. (b) Matched-voltage load leaves $t_\mathrm{first}$ unchanged ($p=0.892$) but slows $t_{50\%}$ ($+27.7$~ms, $p=0.015$) and 40-Hz lag ($+36.8$~ms).}
    \label{fig:stage2}
\end{figure}

This exposes a bench-to-deploy phase trap. During walking, obs[12:36] at tick $k$ reads $\tilde{q}[k-1]$, which was updated from $u[k-1]$ and so describes the joint 50~ms later, not 14~ms later. Re-scoring the 40-Hz traces against $\hat{q}(t_k)$ at $t_k=t_{k-1}+50$~ms reverses the unloaded bench win (Fig.~\ref{fig:stage2}a). The unshifted Model~C (Shared observer, $2\zeta/\omega_n\approx79$~ms) had halved immediate-poll MAE (1.68$^\circ$--2.04$^\circ$ $\to$ 0.64$^\circ$--0.94$^\circ$), but at the deployment phase the Nominal 40-ms observer beats the Shared second-order observer on FL (0.93$^\circ$ vs.\ 1.01$^\circ$), FR (0.80$^\circ$ vs.\ 0.94$^\circ$) and BL (0.81$^\circ$ vs.\ 0.96$^\circ$), trailing only on BR (1.09$^\circ$ vs.\ 0.87$^\circ$). The bench fit has already absorbed most of the 50-ms tick, so at deployment it counts that tick twice. Under standing load at $t_k$, both rise to 1.20$^\circ$--3.90$^\circ$ MAE and differ by only 0.02$^\circ$--0.42$^\circ$.

\subsection{Once Aligned by 50~ms, One Outlier Servo Stands Out}

If phase is the main issue, a timing correction should recover most of the error. Shifting the first-order observer by one 50-ms step drops the fitted time constants from 86--108~ms to 38.7~ms (FL), 45.0~ms (FR), 39.6~ms (BL) and 58.9~ms (BR). Three calves now sit close to our default 40-ms filter, leaving BR about 19~ms slower. Raw-PWM Step 0 tests, which use no calibration curves at all, confirm that this BR unit is genuinely slower hardware (71.3-ms base offset vs.\ 54--57~ms on the other legs).

\begin{figure}[htbp]
    \centering
    \includegraphics[width=\columnwidth]{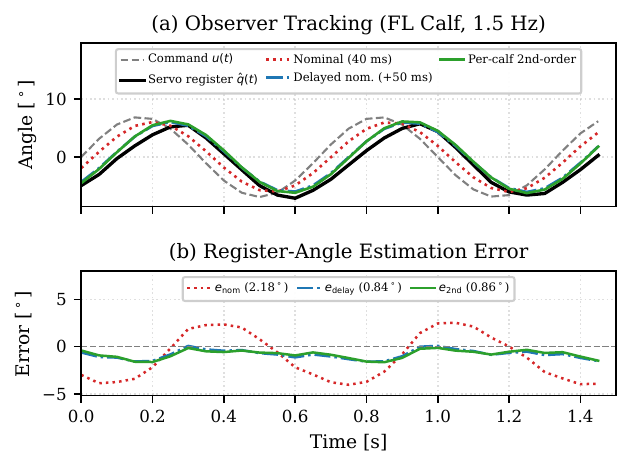}
    \caption{Observer tracking on a held-out 1.5-Hz profile for the front-left calf. (a) Command $u(t)$, register angle $\hat{q}(t)$, and the nominal, delayed nominal and per-calf second-order observers. (b) Prediction error: the 50-ms delay cuts trace MAE from 2.18$^\circ$ to 0.84$^\circ$ ($-48.1\%$ over all five FL held-out profiles).}
\label{fig:tracking}
\end{figure}

\subsection{Benchmarking Observers on Held-Out Benchtop Tests}

With the timing picture in place, we test H2 on five unseen profiles per calf (Table~\ref{tab:mae}; Fig.~\ref{fig:tracking}). Three lessons emerge:

\begin{enumerate}
    \item \textbf{A 50-ms shift does most of the work:} Delaying the default 40-ms filter by one step cuts register error by 48.1\%--61.4\% on all four calves, far more than tuning the filter speed alone.
    \item \textbf{Second-order complexity helps only the slow leg:} After the shift, a second-order filter changes error on FL, FR and BL by at most 0.034$^\circ$; only BR improves meaningfully (1.098$^\circ$ $\to$ 0.811$^\circ$, $-26.1\%$).
    \item \textbf{Register gains vanish inside linkage play:} Every difference among delayed and calibrated observers ($\le0.39^\circ$) is far below the 3$^\circ$--5$^\circ$ play at the four-bar pushrod that drives the foot.
\end{enumerate}

\begin{table*}[htbp]
    \centering
    \caption{Held-out register-angle MAE ($^\circ$, five profiles per calf). Delayed 2nd is the 50-ms shifted Model~D; Per-calf 2nd is the unshifted Model~C of Table~\ref{tab:fits}; Shared uses $\omega_n=22.492$~rad/s, $\zeta=0.889$. Reductions A and B are relative to the nominal observer.}
    \label{tab:mae}
    {\footnotesize
    \setlength{\tabcolsep}{3pt}
    \begin{tabular}{lccccccccc}
        \toprule
        Calf & Nominal & Tuned 1st & Delayed nominal & Delayed tuned 1st & Delayed 2nd & Per-calf 2nd & Reduction A & Shared & Reduction B \\
        \midrule
        FL & 1.851 & 1.432 & 0.961 & 0.962 & 0.931 & \textbf{0.907} & 51.0\% & 0.915 & 50.6\% \\
        FR & 1.850 & 1.292 & 0.715 & 0.733 & 0.749 & 0.719 & 61.1\% & \textbf{0.702} & 62.1\% \\
        BL & 1.922 & 1.350 & 0.921 & 0.921 & 0.941 & \textbf{0.916} & 52.3\% & 0.921 & 52.1\% \\
        BR & 2.447 & 1.710 & 1.180 & 1.098 & 0.811 & \textbf{0.804} & 67.1\% & 1.197 & 51.1\% \\
        \bottomrule
    \end{tabular}}
\end{table*}

\begin{table}[htbp]
    \centering
    \caption{Per-calf fits on six calibration profiles (differential evolution, seed 42). Model~C is unshifted; Model~D uses a 50-ms delay; $\tau_\mathrm{shift}$ is the shifted first-order time constant (ms).}
    \label{tab:fits}
    {\footnotesize
    \setlength{\tabcolsep}{3pt}
    \begin{tabular}{lccccc}
        \toprule
        Calf & $\omega_{n,C}$ & $\zeta_C$ & $\tau_\mathrm{shift}$ & $\omega_{n,D}$ & $\zeta_D$ \\
        \midrule
        FL & 19.78 & 0.829 & 38.7 & 49.998 & 0.970 \\
        FR & 17.35 & 0.763 & 45.0 & 49.835 & 1.109 \\
        BL & 21.05 & 0.895 & 39.6 & 49.797 & 0.951 \\
        BR & 13.68 & 0.649 & 58.9 & 26.625 & 0.786 \\
        \bottomrule
    \end{tabular}}
\end{table}

\subsection{Why 20-Hz Zero-Order Hold Limits Second-Order Identifiability}

Why did second-order modeling fail on three calves? Fits under two search ceilings ($\omega_n\le50$ or $100$~rad/s; Table~\ref{tab:fits}) point to a discrete-time ZOH identifiability limit rather than aliasing. The fitted natural frequencies ($\omega_n\approx21$--24~rad/s, or 3.3--3.9~Hz) lie well below the 10-Hz (62.8~rad/s) Nyquist limit. However, FL, FR and BL have shifted time constants shorter than one control period ($\tau_\mathrm{shift}=38.7$--45.0~ms $<\Delta t=50$~ms) and heavy damping ($\zeta\approx0.8$--0.9), so over 70\% of each step response settles before the next sample arrives. With almost no curvature visible between samples, the optimizer drives $\omega_n$ to the ceiling (about 99~rad/s under the 100-rad/s cap) for a $<0.02^\circ$ change in MAE.

Only the slower BR servo ($\tau_\mathrm{shift}=58.9$~ms) spans enough samples for a repeatable interior fit ($\omega_n=26.8\pm0.4$~rad/s, $\zeta=0.789\pm0.012$). Interleaved reads at about 40~Hz resolve interior poles on FL ($\omega_n=21.8$~rad/s, $\zeta=0.84$) and FR ($\omega_n=20.9$~rad/s, $\zeta=0.79$) as well as BR ($\omega_n=24.4$~rad/s). On held-out 20-Hz immediate-poll profiles (Table~\ref{tab:mae}), the shared unshifted observer cuts bench MAE by 51\%--62\% and matches the per-calf fits within 0.02$^\circ$ on FL, FR and BL, while trailing a custom BR fit (1.20$^\circ$ vs.\ 0.80$^\circ$).

\subsection{Runway Benchmark and Why the Gain Disappeared}

\begin{figure*}[htbp]
    \centering
    \includegraphics[width=0.96\textwidth]{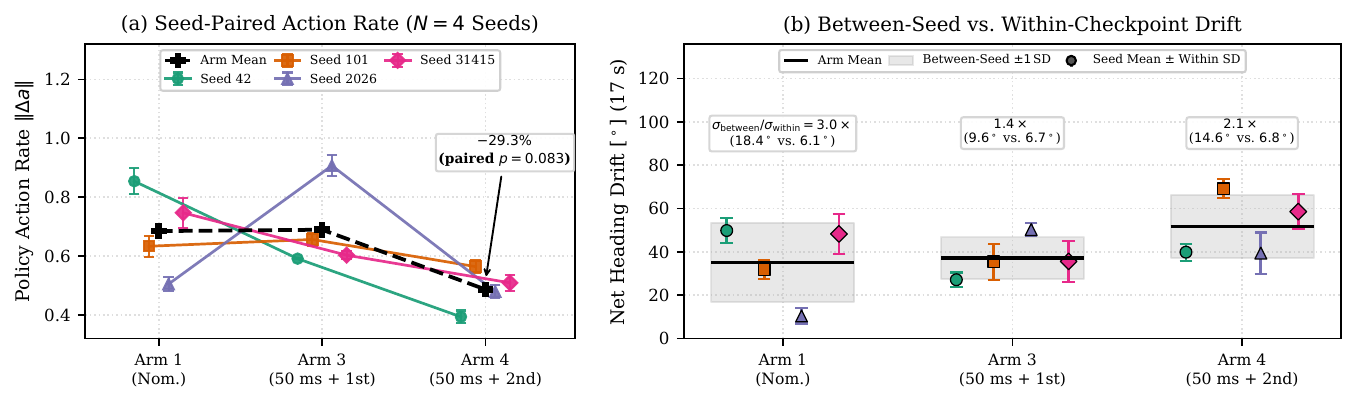}
    \caption{Multi-seed hardware benchmark (36 trials: 4 seeds $\times$ 3 runs per arm). (a) Seed-paired policy action rate $\|\Delta a\|$ (Arm~4 vs.\ Arm~3: $-29.3\%$, paired $p=0.083$, not significant). (b) Net heading drift over 17.0~s: within-seed repeatability ($\sigma_\mathrm{within}\in[6.1^\circ,6.8^\circ]$) versus wider between-seed spread ($\sigma_\mathrm{between}\in[9.6^\circ,18.4^\circ]$; descriptive ratios 3.0$\times$, 1.4$\times$, 2.1$\times$). Seed colors and markers in (b) follow the legend in (a).}
    \label{fig:runway}
\end{figure*}

The bench sets clear expectations, and we now test H3 over 36 runway trials (Fig.~\ref{fig:runway}; Tables~\ref{tab:pooled} and~\ref{tab:seed}). Every 20-s walk at 0.20~m/s was completed without a fall; since 100\% survival provides no dynamic range, we evaluate attitude stability, gyro-integrated heading drift, and action smoothness. Across $N=4$ seed means, no metric showed a significant difference between controllers. Arm~3 vs.\ Arm~1 left roll RMS essentially unchanged ($\Delta=-0.07^\circ$, 95\% CI $[-1.10^\circ,+0.96^\circ]$, $p=0.846$), and Arm~4 vs.\ Arm~3 gave wide CIs for action smoothing ($-0.203$, $-29.3\%$, CI $[-0.454,+0.048]$, $p=0.083$), heading drift ($+14.7^\circ$, CI $[-15.6^\circ,+44.9^\circ]$, $p=0.221$), roll ($+0.25^\circ$, CI $[-0.85^\circ,+1.34^\circ]$, $p=0.527$) and pitch ($-0.09^\circ$, CI $[-0.38^\circ,+0.21^\circ]$, $p=0.406$).

\begin{table}[htbp]
    \centering
    \caption{Descriptive pooled summaries over 36 walks ($N=12$ trials per arm; gyro-$z$-integrated drift). Tests use seed means ($N=4$) to avoid pseudo-replication; per-seed values are in Table~\ref{tab:seed}. $^\dagger$Steady-state SD.}
    \label{tab:pooled}
    {\scriptsize
    \setlength{\tabcolsep}{3pt}
    \begin{tabular}{lccc}
        \toprule
        Metric & Arm~1 & Arm~3 & Arm~4 \\
        \midrule
        Training delay & $\mathcal{U}[16.5,40]$~ms & Fixed 50~ms & Fixed 50~ms \\
        Deployed observer & Nominal & Nominal & Shared \\
        Start voltage (V) & $12.20\pm0.13$ & $12.16\pm0.11$ & $12.12\pm0.09$ \\
        Roll RMS ($^\circ$) & $2.97\pm0.79$ & $2.90\pm0.88$ & $3.15\pm0.68$ \\
        Peak roll ($^\circ$) & $6.11\pm1.03$ & $6.02\pm1.08$ & $6.42\pm0.85$ \\
        Pitch RMS ($^\circ$) & $2.19\pm0.19$ & $2.25\pm0.45$ & $2.16\pm0.24$ \\
        Pitch mean ($^\circ$) & $-0.64\pm0.89$ & $-0.16\pm1.18$ & $+0.12\pm0.86$ \\
        Pitch fluct. SD$^\dagger$ ($^\circ$) & $1.92\pm0.11$ & $1.98\pm0.22$ & $2.00\pm0.15$ \\
        Yaw drift rate ($^\circ$/s) & $2.07\pm1.02$ & $2.18\pm0.61$ & $3.05\pm0.85$ \\
        Net heading drift ($^\circ$) & $+35.13\pm17.40$ & $+37.11\pm10.42$ & $+51.77\pm14.44$ \\
        Action rate $\|\Delta a\|$ & $0.685\pm0.140$ & $0.689\pm0.135$ & $\mathbf{0.487\pm0.067}$ \\
        Inference / loop (ms) & 0.34 / 6.17 & 0.35 / 6.25 & 0.33 / 6.30 \\
        Control period (ms) & 50.0 & 50.0 & 50.0 \\
        \bottomrule
    \end{tabular}}
\end{table}

\begin{table}[htbp]
    \centering
    \caption{Seed-level hardware metrics: mean $\pm$ SD ($N=3$ trials per seed).}
    \label{tab:seed}
    {\scriptsize
    \setlength{\tabcolsep}{3pt}
    \begin{tabular}{llcccc}
        \toprule
        Arm & Seed & Roll RMS ($^\circ$) & Peak roll ($^\circ$) & Net drift ($^\circ$) & $\|\Delta a\|$ \\
        \midrule
        1 & 42 & $3.18\pm0.52$ & $6.62\pm0.82$ & $+49.9\pm5.6$ & $0.854\pm0.044$ \\
        1 & 101 & $3.41\pm0.83$ & $6.55\pm1.00$ & $+31.9\pm4.3$ & $0.633\pm0.036$ \\
        1 & 2026 & $3.09\pm1.10$ & $6.00\pm1.45$ & $+10.4\pm3.5$ & $0.505\pm0.024$ \\
        1 & 31415 & $2.22\pm0.21$ & $5.28\pm0.60$ & $+48.3\pm9.3$ & $0.747\pm0.050$ \\
        \midrule
        3 & 42 & $3.39\pm0.19$ & $6.67\pm0.30$ & $+27.2\pm3.3$ & $0.591\pm0.002$ \\
        3 & 101 & $2.77\pm1.13$ & $5.42\pm1.19$ & $+35.4\pm8.2$ & $0.656\pm0.021$ \\
        3 & 2026 & $2.53\pm1.15$ & $5.78\pm1.22$ & $+50.3\pm3.0$ & $0.907\pm0.037$ \\
        3 & 31415 & $2.93\pm1.01$ & $6.20\pm1.43$ & $+35.6\pm9.6$ & $0.603\pm0.013$ \\
        \midrule
        4 & 42 & $2.85\pm0.49$ & $5.97\pm0.70$ & $+39.9\pm3.9$ & $0.394\pm0.021$ \\
        4 & 101 & $2.68\pm0.13$ & $5.87\pm0.21$ & $+69.1\pm4.4$ & $0.564\pm0.022$ \\
        4 & 2026 & $3.51\pm0.73$ & $6.90\pm0.99$ & $+39.5\pm9.5$ & $0.479\pm0.022$ \\
        4 & 31415 & $3.57\pm0.90$ & $6.93\pm0.98$ & $+58.6\pm7.9$ & $0.509\pm0.027$ \\
        \bottomrule
    \end{tabular}}
\end{table}

\begin{figure*}[htbp]
    \centering
    \includegraphics[width=\textwidth]{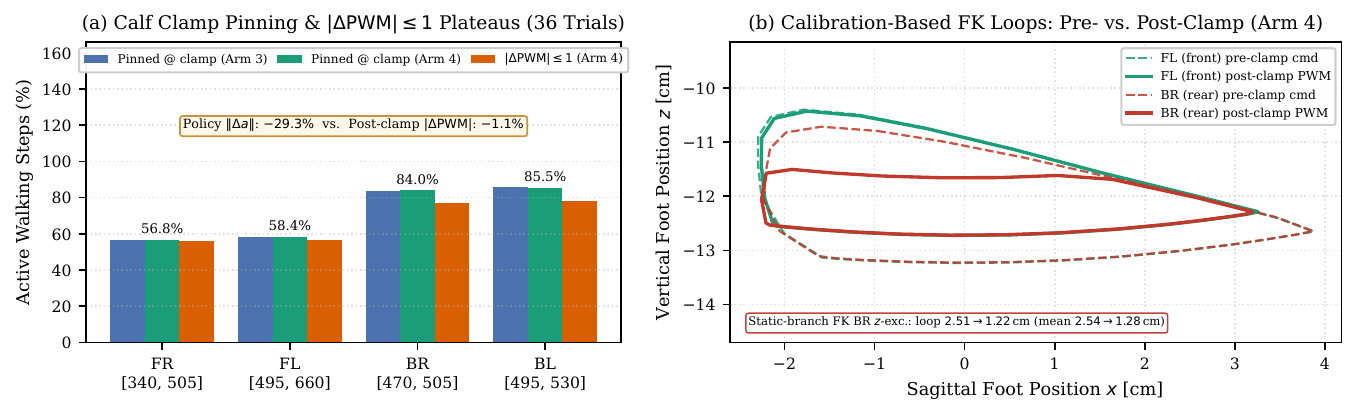}
    \caption{Runway audit over 36 trials (steps 61--400). (a) Calf PWM clamp pinning (84.0\% BR, 85.5\% BL in Arm~4) and $\le1$-PWM plateaus (77.1\%--78.3\% rear), reducing $-29.3\%$ $\|\Delta a\|$ smoothing to $-1.1\%$ $|\Delta\mathrm{PWM}|$. (b) Static-branch FK loops (BR $z$-excursion: $2.51\to1.22$~cm loop; $2.54\to1.28$~cm mean).}
    \label{fig:audit}
\end{figure*}

\textbf{Why smoother actions never reached the floor:} The policy did become smoother with the calibrated observer, yet the robot walked no better. Either the policy ignored the observer, or something downstream blocked its commands. Auditing all 12{,}240 active walking ticks separates the two, although observational logs cannot isolate each downstream factor (Fig.~\ref{fig:audit}):

\begin{enumerate}
    \item \textbf{Clamps held the rear knees at the boundary:} Despite 29.3\% smoother policy outputs, tight limits pinned the rear knees against hard PWM stops on 83.6\%--85.8\% of steps, and rear commands changed by $\le1$~PWM on about three of every four ticks. The post-clamp $|\Delta\mathrm{PWM}|$ that reached the motors changed by only $-1.1\%$.
    \item \textbf{The observer listened before the clamp:} It received the policy's requested CPG angles rather than the clipped PWM, so its estimate drifted 3.43$^\circ$--4.79$^\circ$ MAE away from the clamped leg positions.
    \item \textbf{Tight rear clamps halved the reconstructed foot excursion:} Single-branch static four-bar kinematics without hysteresis or weight flex (Fig.~\ref{fig:audit}b) show the 35-PWM rear window compressing vertical foot excursion from about 2.5~cm to 1.2--1.3~cm (vs.\ about 2.3~cm at the front).
\end{enumerate}

\textbf{ABBA comparison under relaxed rear clamps:} These findings motivated the follow-up. Across the two counterbalanced blocks ($N=4$ seeds, matched start near 12.1~V, $p=0.566$; Table~\ref{tab:followup}), Arms~3 and~4 both ran the modified stack described in Section~III-E, so the suite does not isolate old vs.\ new clamps. Command-level checks confirmed that the fixes took hold: rear pinning became symmetric at about 56\%, static-FK rear excursion more than doubled (about 2.6~cm), and observer-to-clamp MAE fell (1.1$^\circ$--1.2$^\circ$ for Arm~3; 2.4$^\circ$--2.5$^\circ$ for Arm~4).

The fixes came at a cost. Wider rear swing and a shorter ramp with zeroed thigh trims degraded attitude on both arms (not directly comparable to Table~\ref{tab:pooled} because of the rotated IMU axes): roll SD rose to about 6.8$^\circ$ (RMS about 6.9$^\circ$), and pitch sagged to a $-11.7^\circ$ mean (SD 3.5$^\circ$, RMS 12.1$^\circ$--12.4$^\circ$), a rear-heavy posture that calls for compensating thigh trims and duty-factor tuning. Arm~4 minus Arm~3 again showed no detectable gain, with wide 95\% CIs for action rate ($-0.046$, $[-0.276,+0.184]$, $p=0.569$), post-clamp $|\Delta\mathrm{PWM}|$ (all 12: $+0.26$, $[-0.67,+1.19]$, $p=0.442$; calves $p=0.869$), roll RMS ($-0.04^\circ$, $[-1.31^\circ,+1.23^\circ]$, $p=0.920$), pitch RMS ($-0.29^\circ$, $[-3.22^\circ,+2.63^\circ]$, $p=0.772$) and the noise-dominated $|$Net Yaw$|$ ($+10.4^\circ$, $[-49.2^\circ,+70.1^\circ]$, $p=0.617$).

\textbf{Extended-duration check:} To confirm clean 20-Hz timing over longer walks, we ran two continuous indoor Arm~1 trials without readback (101.6~s and 148.0~s; Table~\ref{tab:long}). Neither fell or missed a 50-ms tick ($p_{95}\le52.0$~ms). The 11.7\%--12.6\% gap between summed 20-Hz heading steps and the roughly 200-Hz gyro comes from quick left-right body wiggles cancelling within each 50-ms interval, so loop timing holds up over several minutes.

\begin{table}[b]
    \centering
    \caption{Extended-duration trials ($t\ge3$~s steady state; Arm~1). The unwrapped $\sum|\Delta\psi_k|$ sits 11.7\%--12.6\% below $\overline{|\omega_{z,\mathrm{meas}}|}T$ because of cancellation in the $\sim$200-Hz IMU signal.}
    \label{tab:long}
    {\scriptsize
    \setlength{\tabcolsep}{3pt}
    \begin{tabular}{lcc}
        \toprule
        Metric & Trial 1 (\texttt{v160}) & Trial 2 (\texttt{v161}) \\
        \midrule
        Total / steady duration (s) & 101.59 / 98.57 & 148.03 / 145.01 \\
        Total / steady steps & 2{,}020 / 1{,}960 & 2{,}961 / 2{,}901 \\
        Cmd.\ $|\omega_z|$ mean / max (rad/s) & 0.114 / 0.300 & 0.127 / 0.300 \\
        Meas.\ $|\omega_z|$ mean / max (rad/s) & 0.221 / 0.978 & 0.213 / 2.233 \\
        Unwrapped $\sum|\Delta\psi|$ / net yaw ($^\circ$) & 1{,}102.6 / +312.5 & 1{,}546.3 / $-52.1$ \\
        Roll / pitch RMS ($^\circ$) & 4.68 / 2.88 & 4.36 / 2.60 \\
        Inference / loop mean (ms) & 0.75 / 10.76 & 0.81 / 10.83 \\
        Control period mean ($p_{95}$, ms) & 50.0 (51.9) & 50.0 (52.0) \\
        \bottomrule
    \end{tabular}}
\end{table}

\subsection{Did the Policies Actually Learn in Simulation?}

Before blaming the hardware, we rule out one last possibility: poor learning in simulation. All 16 Isaac Lab runs (4 seeds $\times$ Arms 1, 3, 4 and 5; Arm~2 omitted) converged cleanly. Arm~4 reached the lowest simulated yaw wobble ($-9.4\%$ vs.\ baseline) at matching reward, while broad delay randomization (Arm~5) scored a slightly lower return. Each policy was scored in its own simulated world, and instantaneous wobble does not capture real heading drift, so these runs cannot replace hardware tests. They do show that training succeeded and that downstream hardware limits masked the gains on the runway.

\begin{table}[htbp]
    \centering
    \caption{Follow-up hardware suites: (1) matched-voltage load isolation ($D=50$~ms for \texttt{Step 0}); (2) two-block ABBA comparison (shared widened limits, BR curve, post-clamp input, rotated IMU axes, 15-ms ramp; $N=4$ seeds, mean $\pm$ SD). Attitude is not comparable to Table~\ref{tab:pooled}; FK excursion is a static-branch reconstruction. $^*$Complete cases excluding 9 right-censored stalls. $^\dagger$Descriptive paired difference over 16 calf-profile runs.}
    \label{tab:followup}
    {\scriptsize
    \setlength{\tabcolsep}{3pt}
    \resizebox{\columnwidth}{!}{\begin{tabular}{lccc}
        \toprule
        \multicolumn{4}{l}{\textbf{1) Matched-voltage load isolation (12.0--12.3~V, 4 calves)}}\\
        \midrule
        Metric & In-air & Standing & Comparison \\
        \midrule
        \texttt{Step 0} $t_\mathrm{first}$ ($n=40,40$; ms) & $45.29\pm17.76$ & $44.66\pm23.26$ & $p=0.892$ \\
        \texttt{Step 0} $t_{50\%}$ ($n=40,31$; ms)$^*$ & $77.42\pm9.01$ & $105.07\pm59.22$ & $p=0.015$ \\
        40-Hz wave lag ($N=16$; ms) & 101.8 & 138.6 & $+36.8\pm21.3^\dagger$ \\
        \midrule
        \multicolumn{4}{l}{\textbf{2) Counterbalanced ABBA suite (shared fixes, $N=4$ seeds)}}\\
        \midrule
        Metric & Arm~3 (1st) & Arm~4 (2nd) & Comparison \\
        \midrule
        Start voltage (V) & $12.14\pm0.07$ & $12.10\pm0.08$ & $p=0.566$ \\
        Rear pinning BR / BL (\%) & 56.4 / 56.0 & 56.6 / 56.0 & symmetric \\
        FK rear excursion BR / BL (cm) & 2.62 / 2.55 & 2.63 / 2.58 & $>2\times$ prior \\
        Action rate $\|\Delta a\|$ & $0.718\pm0.129$ & $0.672\pm0.132$ & $p=0.569$ \\
        $|\Delta\mathrm{PWM}|$ (all 12 / calves) & 5.50 / 5.77 & 5.76 / 5.81 & 0.442 / 0.869 \\
        Roll / pitch RMS ($^\circ$) & 6.89 / 12.36 & 6.85 / 12.07 & 0.920 / 0.772 \\
        $|$Net yaw drift$|$ ($^\circ$) & $16.2\pm6.5$ & $26.6\pm32.0$ & $p=0.617$ \\
        \bottomrule
    \end{tabular}}}
\end{table}

\section{Discussion and Limitations}

\subsection{Mechanistic Summary Across Timing, Identification, and Mechanics}

Combining the timing (H1) and observer-phase (H2) findings resolves the bench-to-runway disconnect. At 20~Hz, ZOH excitation hides sub-tick poles whenever $\tau_\mathrm{shift}<50$~ms, so the FL and FR second-order parameters resolve only at about 40~Hz (BR remains a single unit, $N=1$). More directly, fitting an unshifted second-order model to immediate +14-ms polls double-counts the 50-ms tick at the deployment phase (+50~ms after $u[k-1]$), which is why it trails the nominal filter when unloaded on three calves. Standing weight adds 27.7~ms to the completed rise time ($p=0.015$) and, descriptively, 36.8~ms to 40-Hz lag, and every sub-degree ($\le0.39^\circ$) register-level difference stays below both the standing-load error (1.20$^\circ$--3.90$^\circ$) and the 3$^\circ$--5$^\circ$ pushrod play. The observer comparison was decided at a scale the hardware could not resolve.

\subsection{Reconciling Prior Work, Power Limits, and Scope}

Our null Arm~3 vs.\ Arm~1 result ($p=0.846$, CI $[-1.10^\circ,+0.96^\circ]$) differs from \citet{weddington2026cost}, who found strong benefits from a forward delay model and a time-aware emergent-CPG policy on cost-constrained quadrupeds including Mini Pupper~2. Three differences explain the contrast: first, our hard-coded Hopf CPG guarantees 100\% survival on flat 0.20~m/s walks, leaving no room to show fewer failures; second, Arm~1 already trained with 16.5--40~ms delay randomization, a small contrast with Arm~3's fixed 50~ms; and third, between-seed spread is 1.4--3.0$\times$ larger than within-seed repeatability, so $N=4$ seeds falls far short of the roughly 15 needed for a 15$^\circ$ drift shift, or roughly 62 for 0.25$^\circ$ of roll.

Without equivalence tests (TOST), $p=0.44$--$0.92$ and wide CIs show no statistically detectable observer advantage, not proof of zero effect, and the ABBA suite neither isolates clamps nor ranks causes. The limitations set the next steps: one robot and servo model (BR, $N=1$); an ABBA suite that changed several settings at once and worsened untrimmed attitude; no forward speed, distance, tracking error or cost of transport; and, without a logic analyzer or optical encoder, unmeasured sub-stage timing and loaded dynamic $q(t)$.

\section{Conclusion}

Tracing the command-to-foot chain on the ROSpug yields four findings. First, single-servo STM32 polling (about 20~ms per joint) forces open-loop control, and direct Step 0 tests ($N=480$) show an interval-censored pre-motion wait of about 46~ms; at matched voltage, standing load leaves initial timing unchanged ($p=0.892$) but adds 27.7~ms to the completed 50\% rise ($p=0.015$, excluding 9 stalled lifts) and a descriptive 36.8~ms to 40-Hz lag. Second, sub-tick $\tau_\mathrm{shift}<50$~ms limits second-order identifiability under 20-Hz ZOH (resolved on FL and FR at about 40~Hz), and scoring at the true deployment phase (+50~ms) shows that fitting to +14-ms polls double-counts the tick, erasing the unloaded edge on three of four calves while differences stay inside the 3$^\circ$--5$^\circ$ play. Third, runway audits reveal 84\%--86\% rear-clamp pinning and large seed variance, with inconclusive observer tests at $N=4$ seeds ($p=0.083$--$0.846$). Fourth, under relaxed rear bounds, the BR curve, post-clamp input and rotated IMU axes, the ABBA follow-up still shows no Arm~4 advantage ($p=0.44$--$0.92$), and untrimmed swing degrades attitude.

On this platform, benchtop observer gains did not survive the move to the deployment phase, and four seeds lacked the power to reveal smaller effects. Stage-2 validation will need single-factor clamp and phase ablations under matched IMU frames, external ground-truth tracking and more seeds. More broadly, scoring an observer at the instant the policy actually reads it should be a routine check before any bench-calibrated model is deployed.

\bibliographystyle{plainnat}
\bibliography{references}

\end{document}